%% file: main.tex
\documentclass[10pt,twocolumn,letterpaper]{article}
\usepackage[pagenumbers]{cvpr}
\input{preamble}
\definecolor{cvprblue}{rgb}{0.21,0.49,0.74}
\usepackage[pagebackref,breaklinks,colorlinks,allcolors=cvprblue]{hyperref}
\def\confName{CVPR}
\def\confYear{2027}
\title{\method: Closing the Context-Detail Reciprocal Refinement Loop for Lightweight UHD Image Restoration}
\author{
Jiaxu Su\textsuperscript{1}, Zhijian Wu\textsuperscript{2}, Chang Xu\textsuperscript{3}, Jun Li\textsuperscript{1}, Yefeng Zheng\textsuperscript{2}\\
{\normalsize \textsuperscript{1}Nanjing Normal University\quad \textsuperscript{2}Westlake University}\\
{\normalsize \textsuperscript{3}University of Sydney}
}
\hypersetup{pdfauthor={Jiaxu Su, Zhijian Wu, Chang Xu, Jun Li, Yefeng Zheng}}
\begin{document}
\maketitle
\input{sec/0_abstract}
\input{sec/1_introduction}

\input{sec/2_related_work}
\input{sec/3_method}
\input{sec/4_experiments}

\input{sec/5_conclusion}

\section*{LLM Usage Statement}
OpenAI Codex assisted with writing code to implement selected operators in the model architecture. It also helped refine the manuscript’s language for clarity and readability.

{\small
\bibliographystyle{ieeenat_fullname}
\bibliography{main}
}
\clearpage
\setcounter{figure}{0}
\setcounter{table}{0}
\renewcommand{\thefigure}{S\arabic{figure}}
\renewcommand{\thetable}{S\arabic{table}}
\renewcommand{\theHfigure}{supplement.\arabic{figure}}
\renewcommand{\theHtable}{supplement.\arabic{table}}
\graphicspath{{fig_appendix/}}
\twocolumn[{
  \centering\Large\bfseries Supplementary Material\par\vspace{1em}
}]
\input{suppl}

\end{document}

%% file: preamble.tex
\usepackage[T1]{fontenc}
\usepackage{multirow}
\usepackage{float}
\usepackage{array}
\usepackage{microtype}
\usepackage{tikz}
\usetikzlibrary{arrows.meta,positioning,fit,calc}
\newcommand{\method}{R\textsuperscript{2}UHD}

\makeatletter
\newcommand{\asfigure}{\def\@captype{figure}}
\newcommand{\astable}{\def\@captype{table}}
\makeatother

\newcommand{\R}{\mathbb{R}}

\DeclareMathOperator{\LN}{LN}

%% file: sec/0_abstract.tex
\begin{abstract}
	Ultra-high-definition (UHD) image restoration must recover global structure and fine detail under tight compute and memory budgets, where quadratic self-attention over 4K resolutions is prohibitive. Assigning context modeling and detail recovery to different resolutions improves efficiency, yet the detail features guiding context modeling may also carry degradation artifacts, motivating refinement of the guidance source itself. We propose \method, a lightweight network that closes a reciprocal refinement loop between global context modeling and spatial detail recovery. At each stage, detail features guide context modeling, the resulting context is fed back to refine the detail state, and the refined state guides the next context update. To keep repeated updates affordable, we introduce Cluster Residual Attention (CRA), which restricts self-attention to compact cluster centers and broadcasts their updates to spatial positions. CRA explicitly preserves the full clustering residual computed before attention, thereby maintaining spatial variations not captured by the centers. Local depthwise convolutions predict corrections from its low- and high-frequency components, which are adaptively gated and added back to the residual. Experiments across four UHD restoration tasks demonstrate that our \method\ consistently outperforms the latest lightweight models UHDRes, IERR, and UHDPromer, using 15\%, 32\%, and 54\% fewer parameters, respectively, while attaining the lowest inference latency and peak GPU memory usage among the compared methods.
\end{abstract}

%% file: sec/1_introduction.tex
\section{Introduction}
Ultra-high-definition (UHD) image restoration requires global context to interpret degradation and spatial detail to recover local structures. Processing millions of pixels, however, makes both computationally demanding. Existing methods reduce costs through low-resolution contextual modeling or compact latent representations~\cite{wang2024uhdformer,liu2025uhdprocesser,liu2025decouple}. A practical design assigns global interaction to a low-resolution stream and preserves spatial information through higher-resolution convolutions, making effective cooperation between the two streams essential.

\begin{figure}[t]
\centering
\includegraphics[width=\linewidth]{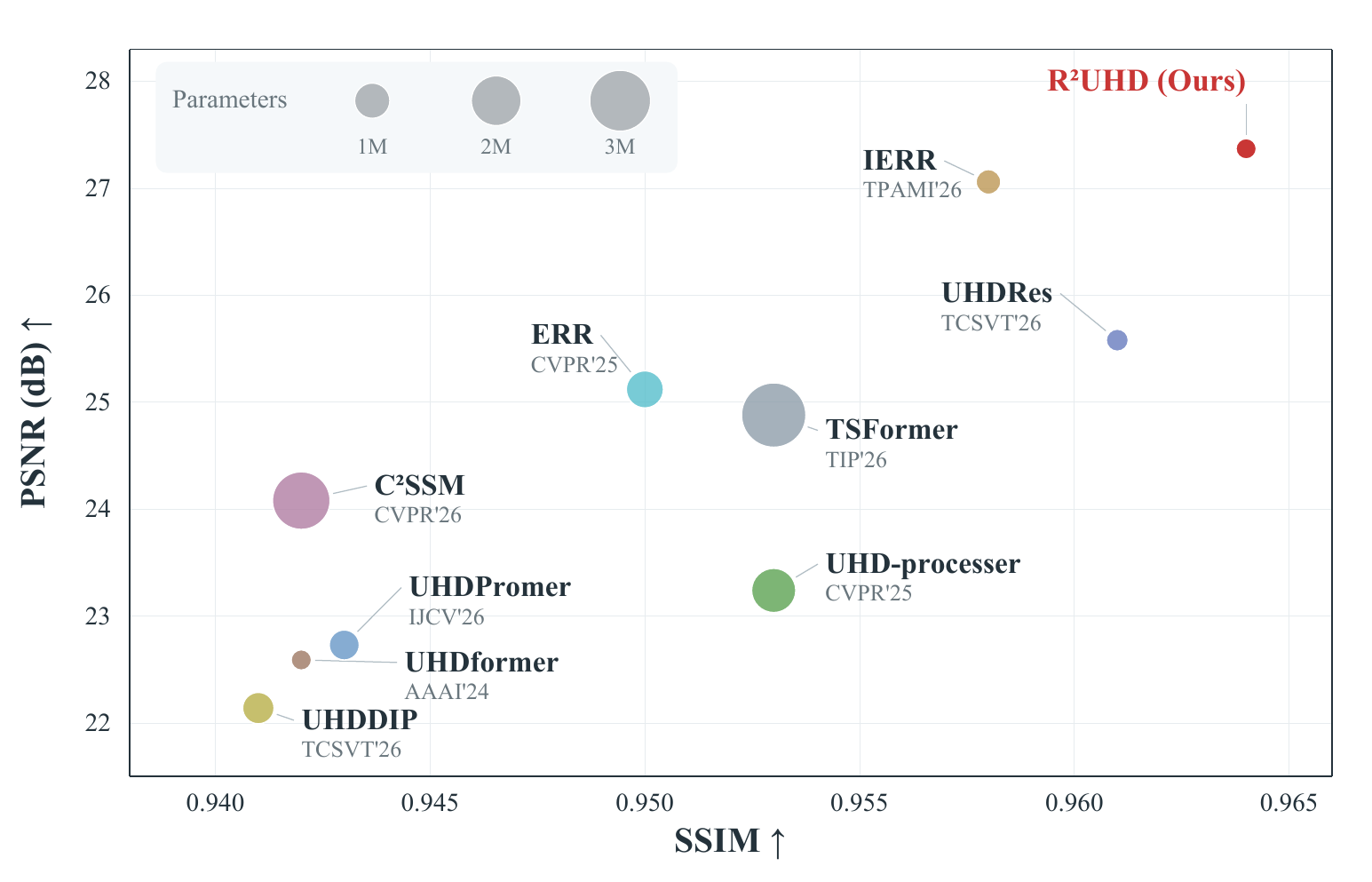}
\caption{\textbf{Comparison of restoration performance and model size on the UHD-Haze dataset~\cite{zheng2021bilateral}.} The horizontal and vertical axes represent SSIM and PSNR, respectively, while bubble area is proportional to the number of model parameters. The proposed \method\ achieves the highest PSNR and SSIM with the smallest parameter count among the compared methods.}
\label{fig:haze-psnr-params}
\end{figure}

Such cooperation depends on the detail features used to guide context modeling. Spatial compression limits the local evidence available to the context stream~\cite{wu2025d2net}, motivating methods such as UHDformer to introduce higher-resolution features~\cite{wang2024uhdformer}. These features may carry degradation artifacts alongside useful spatial cues~\cite{liu2025decouple}. Global context helps interpret local responses, yet existing one-way detail-to-context guidance does not feed the resulting context back to refine the guidance source. We close this loop by using context feedback to refine the detail state that guides subsequent context updates.

We propose \method, a lightweight UHD restoration network with closed-loop reciprocal refinement between global context and spatial detail. A context stream operates at $1/8$ resolution alongside a convolutional detail stream at $1/4$ resolution. At each stage, the current detail state guides the context update, whose resulting context feeds back to refine that state. The refined state then guides the next context update. This stage-wise exchange allows context modeling to refine the spatial evidence used for its own subsequent updates.

Dense spatial attention is costly even at $1/8$ resolution, and applying it at every refinement stage compounds that cost. The well-designed Cluster Residual Attention (CRA) aggregates $N$ spatial features into $K$ centers, applies self-attention among the centers, and broadcasts the updated centers back to the spatial grid using the same soft assignments as in aggregation. The attention matrix thus shrinks from $N\times N$ to $K\times K$, with $K\ll N$.

A small set of centers captures shared structure, leaving some spatial variations beyond the reconstruction. CRA carries these variations forward in the full clustering residual. Two depthwise convolutional branches predict additive corrections from its low- and high-frequency components. Spatial gates use the magnitudes of both components and the center reconstruction before attention to determine the strength of each correction. Applying the gates only to the corrections retains the full residual while keeping local refinement inexpensive.

Experiments on deraining, dehazing, desnowing, and low-light enhancement demonstrate that \method\ achieves state-of-the-art restoration quality while matching the smallest parameter count among the compared methods and reducing inference latency and peak GPU memory usage. Figure~\ref{fig:haze-psnr-params} illustrates its restoration quality at a compact model size on the UHD-Haze dataset~\cite{zheng2021bilateral}.

Our contributions are summarized as follows:
\begin{itemize}
    \item We propose a closed-loop reciprocal refinement framework for lightweight UHD restoration, where detail features guide context modeling and are refined by contextual feedback to guide subsequent context updates.
    \item We introduce Cluster Residual Attention, which reduces global interaction cost through center-level self-attention and refines the complete clustering residual with adaptively gated local depthwise convolutions.
    \item We evaluate \method\ across four UHD restoration tasks and analyze the contributions of bidirectional interaction and residual correction, demonstrating state-of-the-art restoration quality with efficient inference and the smallest parameter count among the compared methods.
\end{itemize}

\input{fig/overview}

%% file: fig/overview.tex
\begin{figure*}[t]
\centering
\includegraphics[width=\textwidth]{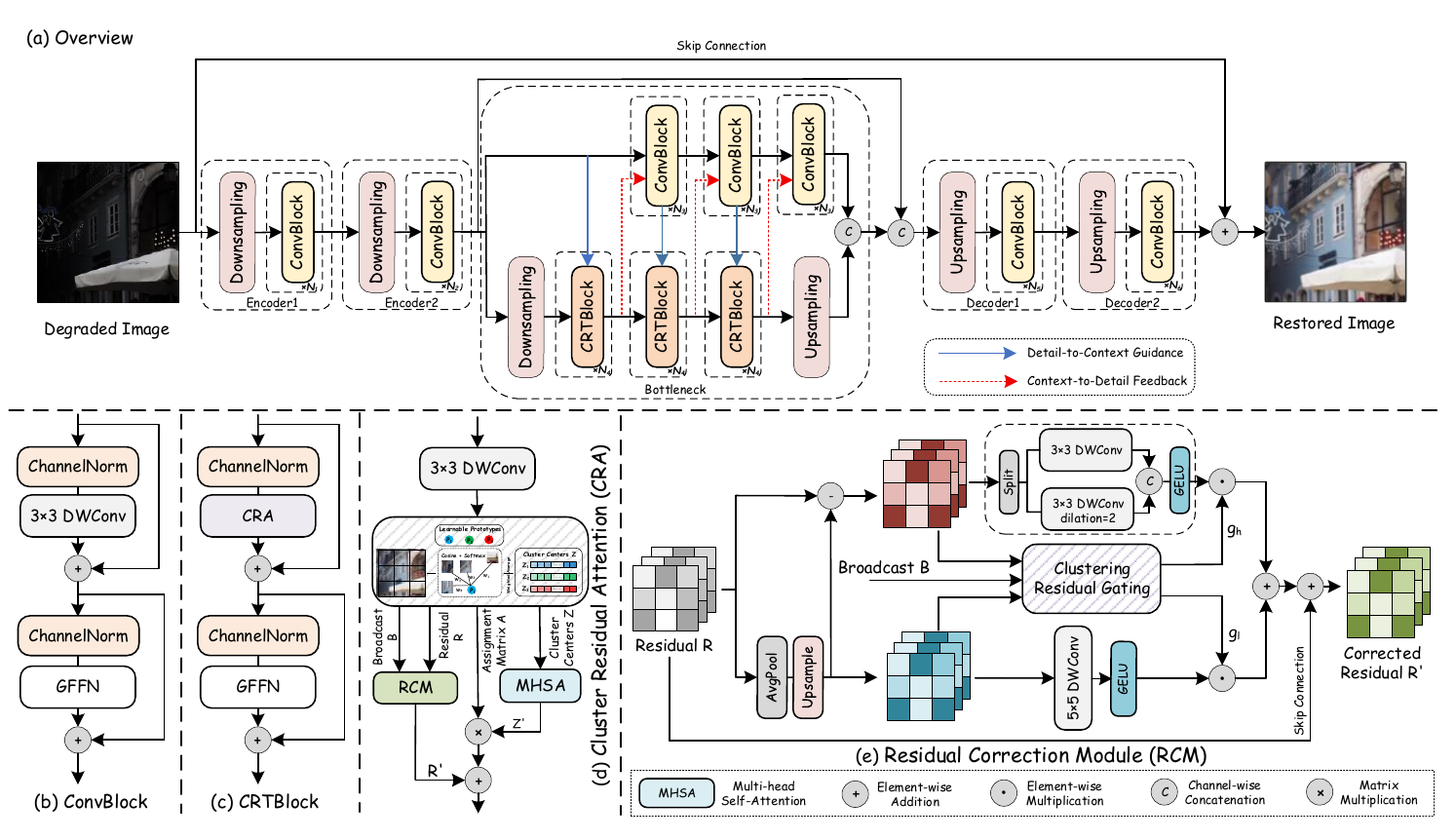}
\caption{\textbf{Architecture of our \method\ and its main components.}
(a) A lightweight encoder-decoder with closed-loop reciprocal refinement between a convolutional detail stream and a Transformer context stream. The detail features refined by context feedback guide subsequent context updates.
(b) ConvBlock combines depthwise convolution with a gated feed-forward network (GFFN).
(c) CRTBlock replaces depthwise convolution with Cluster Residual Attention (CRA).
(d) CRA forms centers through prototype-guided aggregation, performs self-attention among them, and combines the spatial reconstruction from the updated centers with the corrected complementary residual.
(e) The Residual Correction Module (RCM) decomposes the residual into low- and high-frequency branches, which are employed along with the pre-interaction center reconstruction to predict gates that adaptively reweight the corresponding corrections before the subsequent fusion.}
\label{fig:overview}
\end{figure*}

%% file: sec/2_related_work.tex
\section{Related Work}
\subsection{UHD Image Restoration}
UHD image restoration requires global context and spatial detail under substantial computational and memory constraints. Bilateral-learning methods~\cite{zheng2021bilateral} estimate transformations at reduced resolution and apply them with full-resolution guidance. Compression--reconstruction methods operate in compact latent spaces: DreamUHD combines a frequency-enhanced variational autoencoder with high-frequency injection~\cite{liu2025dreamuhd}, UHD-processer integrates latent processing with progressive frequency learning~\cite{liu2025uhdprocesser}, and CD$^2$-VAE disentangles background and degradation features for reconstruction~\cite{liu2025decouple}. Cross-resolution methods offer another route: UHDformer transfers selected higher-resolution features into a low-resolution Transformer~\cite{wang2024uhdformer}, while HiFormer emphasizes high-frequency preservation~\cite{wu2025hiformer}. \method\ explores how context and detail cooperate through repeated refinement. Its asymmetric architecture assigns global interaction to a low-resolution stream and maintains higher-resolution convolutional features.

\subsection{Reciprocal Refinement}
Restoration networks can refine intermediate representations by passing information across iterations, stages, or attention blocks. For super-resolution, DBPN~\cite{haris2018dbpn} alternates learned up- and down-projections. Each unit projects its estimate back to the input resolution and uses the discrepancy to correct it. The reconstruction module combines high-resolution features from successive up-projection stages. SRFBN~\cite{li2019srfbn} carries feedback across recurrent iterations by combining shallow input features with the previous hidden state. Supervising each intermediate reconstruction encourages the state to carry information useful for the next iteration. MPRNet~\cite{zamir2021mprnet} uses intermediate predictions to reweight features before passing them forward. Its cross-stage feature fusion transfers multiscale context to later stages, including the final full-resolution stage. RAMiT~\cite{choi2024ramit} couples spatial and channel attention through cross-branch feedback and integrates multiscale attention features with a hierarchical mixer. In \method, reciprocal refinement couples global context modeling with spatial detail recovery. Detail features guide context modeling, and the resulting context feeds back to refine the detail state used for subsequent guidance.

\subsection{Efficient Global Modeling}
Efficient global modeling reduces the cost of repeated interaction. Uformer restricts attention to windows~\cite{wang2022uformer}, Restormer computes attention across channels~\cite{zamir2022restormer}, and AST combines sparse and dense attention~\cite{zhou2024ast}. Aggregation-based methods use compact representatives. STViT forms super tokens through sparse associations, applies self-attention, and maps updates back to spatial tokens~\cite{huang2023stvit}. SPIN~\cite{zhang2023spin} and CATANet~\cite{liu2025catanet} explore superpixel-based interaction and content-aware token aggregation. C$^2$SSM models cluster dependencies through selective state-space scanning and diffuses context using similarity-based associations~\cite{wu2026c2ssm}. CoDe-SSM addresses the trade-off between compact context aggregation and local detail preservation through prototype-level state-space modeling and a separate detail recovery pathway~\cite{su2026codessm}. CRA performs self-attention over compact cluster centers and broadcasts the updated context to spatial positions while retaining the full clustering residual. Lightweight depthwise convolutions generate additive corrections from its low- and high-frequency components, with adaptive gates controlling their strengths.

%% file: sec/3_method.tex
\section{Methodology}
\label{sec:method}
\subsection{Overall Architecture}
As shown in Figure~\ref{fig:overview}, \method\ consists of a lightweight encoder, closed-loop reciprocal refinement stages, and a reconstruction decoder. Given a degraded image $I\in\R^{H\times W\times3}$, the encoder initializes a context state $G_0$ at $1/8$ resolution for global interaction and a detail state $D_0$ at $1/4$ resolution maintained by lightweight convolutions. The overall computation is
\begin{align}
 \mathcal E(I)&=(G_0,D_0,E), \label{eq:encoding}\\
 (G_t,D_t)&=\mathcal M_t(G_{t-1},D_{t-1};E), \label{eq:stage-update}\\
 \widehat I&=I+\mathcal D(G_T,D_T;E), \label{eq:architecture}
\end{align}
where $\mathcal E$, $\mathcal M_t$, and $\mathcal D$ denote the encoder, the $t$-th interaction stage, and the decoder, respectively. We use $T=3$ independently parameterized stages, each coupling a context update with detail refinement. The retained encoder features $E$ at $1/2$ and $1/4$ resolutions support guidance and reconstruction; the latter initialize $D_0$.

Throughout this section, $[\cdot,\cdot]$ denotes channel concatenation, $\odot$ denotes element-wise multiplication, $\LN$ normalizes channels at each spatial position or token, and $\sigma$ denotes the sigmoid function.

\subsection{Closed-Loop Reciprocal Refinement}
\label{sec:bridge}
Each stage uses the current detail state to guide context modeling and feeds the updated context back to refine the detail state.

\subsubsection*{Detail-to-context Guidance}
The guidance combines fixed encoder context with the evolving detail state. We construct the fixed context $C$ by pooling the encoder features at $1/2$ and $1/4$ resolutions to $1/8$ resolution, concatenating them with $G_0$, and applying two pointwise convolutions separated by GELU. To align $D_{t-1}$ with the resolution of the context stream, we combine an average-pooled path with a local path:
\begin{equation}
 H_t=P_t^{\mathrm{avg}}\!\bigl(\mathcal P_2(D_{t-1})\bigr)
 +s_t\odot\mathcal L_t(D_{t-1}),
 \label{eq:detail-guidance}
\end{equation}
where $\mathcal P_2$ denotes $2\times2$ average pooling, $P_t^{\mathrm{avg}}$ is a pointwise projection, and $\mathcal L_t$ comprises a local convolutional block, pixel unshuffle, and a pointwise projection. The learned channel-wise scale $s_t$ controls the local contribution. A pointwise fusion followed by a local convolutional block, denoted by $\mathcal C_t$, produces the guidance:
\begin{equation}
 Q_t=\mathcal C_t([C,H_t]).
 \label{eq:guidance-fusion}
\end{equation}

Each stage contains $N_4$ context blocks, all conditioned on $Q_t$ before attention. For a block with input $X$, pointwise projections $P_g$ and $P_q$ predict the gate and project the gated guidance, respectively:
\begin{align}
 W&=\sigma\!\left(P_g([\LN(X),Q_t])\right), \label{eq:guidance-gate}\\
 X_g&=X+P_q(W\odot Q_t), \label{eq:guidance-injection}\\
 X_a&=X_g+\operatorname{CRA}(\LN(X_g)), \label{eq:guided-attention}\\
 X_{\mathrm{out}}&=X_a+\operatorname{GFFN}(\LN(X_a)). \label{eq:global-layer-output}
\end{align}
Here, CRA is Cluster Residual Attention (Sec.~\ref{sec:cra}), and GFFN is a gated feed-forward network.

\subsubsection*{Context-to-detail Feedback}
\begin{figure}[t]
\centering
\includegraphics[width=\linewidth]{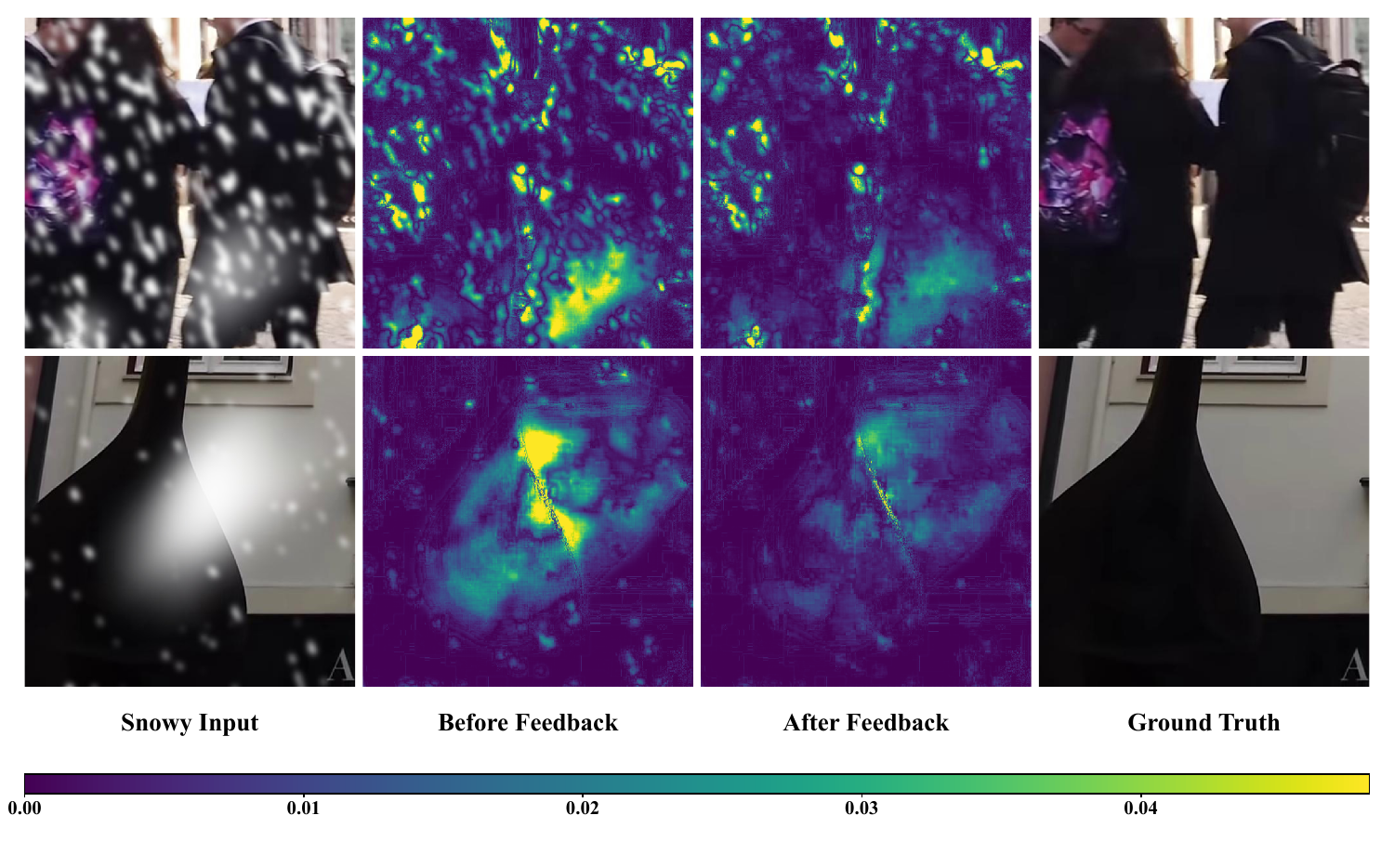}
\caption{\textbf{Detail state quality before and after context-to-detail feedback.} Reconstructions decoded from the post-feedback detail state exhibit visibly lower errors than those decoded from the pre-feedback state. From left to right: snowy input, reconstruction errors before and after feedback, and ground truth. }
\label{fig:feedback-quality}
\end{figure}

The updated context state is mapped to the detail resolution by a pointwise projection followed by pixel shuffle, denoted by $\operatorname{Up}_t$:
\begin{equation}
 F_t=\operatorname{Up}_t(G_t).
 \label{eq:upsampled-feedback}
\end{equation}
Feedback refinement combines three sources: the current detail state $D_{t-1}$, context feedback $F_t$, and original encoder evidence $D_0$. Separate pointwise projections map them to $S_d$, $S_g$, and $S_e$, respectively. A pointwise projection $P_\alpha$ predicts three source logits per channel and spatial position:
\begin{equation}
 \alpha=\operatorname{Softmax}_{\mathrm{src}}\!\left(
 P_\alpha([\LN(S_d),\LN(S_g),\LN(S_e)])\right).
 \label{eq:source-weights}
\end{equation}
Softmax operates across the three sources, yielding weights $\alpha_d$, $\alpha_g$, and $\alpha_e$ that sum to one at each channel and spatial position. Normalized features predict the weights, while the projected source features provide the values. A lightweight convolutional residual predictor $\mathcal R_t$ updates the detail state:
\begin{equation}
 D_t=D_{t-1}+\mathcal R_t\!\left(
 \sum_{j\in\{d,g,e\}}\alpha_j\odot S_j\right).
 \label{eq:feedback}
\end{equation}
This update incorporates global context while retaining access to the original spatial evidence. For $t<T$, the refined detail state $D_t$ is used to construct the guidance $Q_{t+1}$ for the next context update. This cross-stage dependency closes the refinement loop. Figure~\ref{fig:feedback-quality} shows lower reconstruction errors decoded from the post-feedback detail state in the illustrated regions, providing qualitative support for feedback-based refinement.

\subsection{Cluster Residual Attention}
\label{sec:cra}
CRA supports lightweight reciprocal refinement by combining center-level global interaction with local residual correction. Prototype-guided aggregation forms compact cluster centers for self-attention, while a complementary residual retains spatial variations not captured by the center reconstruction. The updated centers are broadcast back to spatial positions and combined with the full residual and adaptively gated frequency corrections predicted by lightweight local convolutions.

\subsubsection*{Prototype-guided Decomposition}
Given a normalized context feature $X$, a pointwise projection and a residual depthwise convolution produce value features $V\in\R^{N\times c}$ after spatial flattening, where $N$ is the number of spatial positions and $c$ is the channel dimension. With $K$ learnable prototypes $P\in\R^{K\times c}$, $K\ll N$, the soft assignment $A\in\R^{N\times K}$ is
\begin{equation}
 A_{ik}=\frac{\exp(\operatorname{sim}(V_i,P_k)/\tau)}
 {\sum_{j=1}^{K}\exp(\operatorname{sim}(V_i,P_j)/\tau)},
 \label{eq:assign}
\end{equation}
where $\operatorname{sim}$ is cosine similarity and $\tau$ is a learned positive temperature. The cluster centers $Z\in\R^{K\times c}$ and their spatial reconstruction $B$ are
\begin{equation}
 Z_k=\frac{\sum_i A_{ik}V_i}{\sum_i A_{ik}+\epsilon},
 \qquad B=AZ,
 \label{eq:reconstruction}
\end{equation}
where $\epsilon$ is a small constant that ensures numerical stability. The prototypes determine assignment, while the centers aggregate features from the current input. We define the complementary residual before any center interaction:
\begin{equation}
 R=V-B.
 \label{eq:complementary-residual}
\end{equation}
Thus, $B$ captures the center-based representation, and $R$ retains the remaining spatial variations. The two pathways below update the centers and correct the residual, respectively.

\subsubsection*{Center-level Global Interaction}
Multi-head self-attention (MHSA)~\cite{vaswani2017attention} and a feed-forward network (FFN) update the centers through two residual steps:
\begin{align}
 \widetilde Z&=Z+\operatorname{MHSA}(\LN(Z)), \label{eq:center-attention}\\
 Z'&=\widetilde Z+\operatorname{FFN}(\LN(\widetilde Z)). \label{eq:center-ffn}
\end{align}
MHSA includes its output projection. The same assignment broadcasts the updated centers back to spatial positions:
\begin{equation}
 B'=AZ'.
 \label{eq:broadcast}
\end{equation}

\subsubsection*{Residual Correction Module}
The Residual Correction Module (RCM) refines the spatial variations in $R$ through low- and high-frequency branches~\cite{cui2025adair}. For local processing, $B$, $B'$, and $R$ are reshaped into spatial feature maps. Following the pooling-and-subtraction decomposition used in restoration~\cite{chen2024highlow}, we obtain
\begin{equation}
 R_l=\mathcal U\!\bigl(\mathcal P_2(R)\bigr),
 \qquad R_h=R-R_l,
 \label{eq:split}
\end{equation}
where $\mathcal U$ denotes nearest-neighbor resizing to the original spatial dimensions. Separate convolutional branches predict the corrections:
\begin{equation}
 U_l=\operatorname{Conv}_l(R_l),\qquad
 U_h=\operatorname{Conv}_h(R_h).
 \label{eq:correction}
\end{equation}
Both branches include activations and channel projections. The low-frequency branch uses a $5\times5$ depthwise convolution. The high-frequency branch applies multiscale depthwise convolutions to separate channel groups, using a standard $3\times3$ convolution for one group and a $3\times3$ convolution with dilation $d=2$ for the other.

\begin{figure}[t]
\centering
\includegraphics[width=\linewidth]{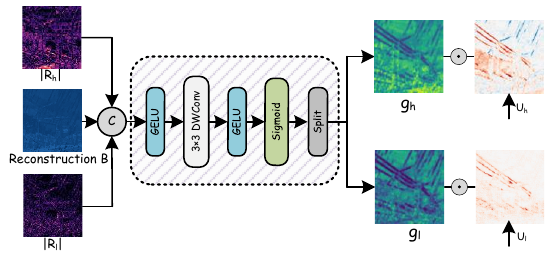}
\caption{\textbf{Clustering Residual Gating (CRG).} CRG uses the low- and high-frequency residual magnitudes $|R_l|$ and $|R_h|$ and the pre-interaction center reconstruction $B$ to predict gates $g_l$ and $g_h$. These gates adaptively weight the low- and high-frequency corrections, respectively.}
\label{fig:crg}
\end{figure}

As illustrated in Figure~\ref{fig:crg}, Clustering Residual Gating (CRG) adapts the correction strengths using residual magnitudes and the pre-interaction center reconstruction:
\begin{equation}
 [g_l,g_h]=\sigma\!\left(
 \operatorname{Conv}_g([|R_l|,|R_h|,B])\right),
 \label{eq:rcm-gates}
\end{equation}
where $\operatorname{Conv}_g$ contains pointwise and depthwise convolutions. Residual magnitudes supply sign-independent response strengths, while $B$ supplies center-represented content; signed residuals remain in the correction branches. The gates are spatially varying and shared within channel groups. RCM combines the gated corrections as
\begin{equation}
 \Delta_r=\operatorname{RCM}(R,B)=g_l\odot U_l+g_h\odot U_h.
 \label{eq:residual-correction}
\end{equation}
The CRA output combines the updated center reconstruction, the complete complementary residual, and its correction:
\begin{equation}
 Y=\operatorname{Proj}\!\left(B'+R+\Delta_r\right),
 \label{eq:cra}
\end{equation}
where $\operatorname{Proj}$ is the output projection.

%% file: sec/4_experiments.tex
\section{Experiments}
\label{sec:experiments}
\begin{figure*}[t]
\centering
\includegraphics[width=0.85\textwidth]{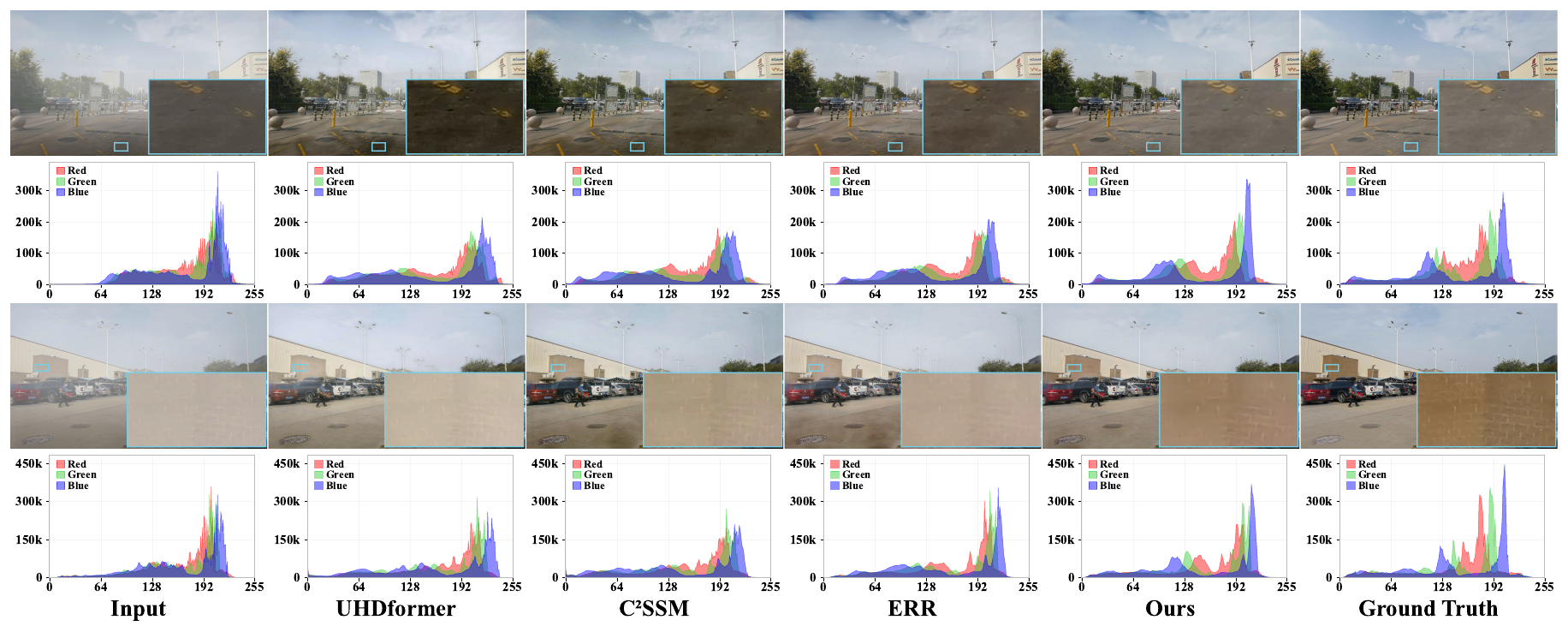}
\caption{Visual comparisons of dehazing performance on the UHD-Haze dataset~\cite{zheng2021bilateral}. Color histograms appear beneath each row of images.}
\label{fig:uhd-haze-visual}
\end{figure*}

\subsection{Experimental Settings}
\label{sec:experimental-settings}
\subsubsection*{Implementation Details}
We implement \method\ in PyTorch and train it on a single NVIDIA RTX 4090 GPU. We use three interaction stages and $K=16$ prototypes in CRA, with feature widths of $[16,24,32]$ at three levels. The block counts in Figure~\ref{fig:overview} are $[N_1,N_2,N_3,N_4,N_5,N_6]=[2,1,3,2,2,3]$. For all UHD restoration tasks, we train the network for 600K iterations using AdamW with an initial learning rate of $5\times10^{-4}$ and cosine annealing. Training uses $768\times768$ patches randomly cropped from 4K images, an effective batch size of 12, and random horizontal and vertical flips for augmentation. The training objective combines the $L_1$ loss~\cite{zhao2017loss}, FFT loss~\cite{cho2021mimo}, and SSIM-based structural loss~\cite{wang2004ssim} in the RGB space.

\subsubsection*{Evaluation}
\label{sec:evaluation}
We evaluate \method\ on 4K-Rain13K~\cite{chen2026udrmixer} for deraining, UHD-Haze~\cite{zheng2021bilateral,wang2024uhdformer} for dehazing, UHD-Snow~\cite{wang2026uhddip} for desnowing, and UHD-LL~\cite{li2023uhdfour} for low-light enhancement. We report PSNR~\cite{huynhthu2008psnr} and SSIM~\cite{wang2004ssim} on all four benchmarks and LPIPS~\cite{zhang2018lpips} for the UHD-Haze comparison and the prototype-count ablation on UHD-Snow. We report trainable parameter counts and measure FLOPs on $1024\times1024$ inputs for the model complexity comparison and $3840\times2160$ inputs for the ablations. We also compare full-frame inference latency and peak GPU memory across input resolutions.

\subsection{Comparisons with the State-of-the-art Methods}
\label{sec:comparison}

\begin{table}[t]
\centering\small
\setlength{\tabcolsep}{0pt}
\renewcommand{\arraystretch}{1.02}
\setlength{\arrayrulewidth}{0.3pt}
\caption{Quantitative comparison of deraining performance on the 4K-Rain13K dataset~\cite{chen2026udrmixer}.}
\label{tab:4k-rain13k}
\resizebox{0.90\linewidth}{!}{\begin{tabular*}{\linewidth}{@{}>{\centering\arraybackslash}p{\dimexpr.34\linewidth-\arrayrulewidth\relax}|>{\centering\arraybackslash}p{\dimexpr.20\linewidth-\arrayrulewidth\relax}|>{\centering\arraybackslash}p{.16\linewidth}>{\centering\arraybackslash}p{\dimexpr.14\linewidth-\arrayrulewidth\relax}|>{\centering\arraybackslash}p{.16\linewidth}@{}}
\toprule[0.8pt]
Methods & Venue & PSNR$\uparrow$ & SSIM$\uparrow$ & Param\\
\midrule[0.3pt]
Restormer~\cite{zamir2022restormer} & CVPR'22 & 33.02 & 0.934 & 26.1M\\
DRSformer~\cite{chen2023drsformer} & CVPR'23 & 32.96 & 0.933 & 33.7M\\
UDR-S2Former~\cite{chen2023udrs2former} & ICCV'23 & 33.36 & 0.946 & 8.53M\\
NeRD-Rain~\cite{chen2024nerdrain} & CVPR'24 & 33.63 & 0.935 & 22.9M\\
MambaIRv2~\cite{guo2025mambairv2} & CVPR'25 & 33.17 & 0.939 & 12.7M\\
ERR~\cite{zhao2025err} & CVPR'25 & 34.48 & 0.952 & 1.13M\\
C$^2$SSM~\cite{wu2026c2ssm} & CVPR'26 & \underline{35.13} & \textbf{0.956} & 2.71M\\
UDR-Mixer~\cite{chen2026udrmixer} & TMM'26 & 34.30 & 0.951 & 4.90M\\
IERR~\cite{zhao2026ierr} & TPAMI'26 & 34.89 & \underline{0.955} & 0.50M\\
UHDRes~\cite{zhao2026uhdres} & TCSVT'26 & 34.93 & \underline{0.955} & 0.40M\\
\midrule[0.3pt]
\method\ (ours) & -- & \textbf{35.24} & \textbf{0.956} & \textbf{0.34M}\\
\bottomrule[0.8pt]
\end{tabular*}
}
\end{table}

\subsubsection*{Image Deraining Results}
On 4K-Rain13K (Table~\ref{tab:4k-rain13k}), \method\ improves PSNR by 0.11\,dB over C$^2$SSM while matching its SSIM and using approximately one-eighth as many parameters. It also improves PSNR by 0.31 and 0.35\,dB over UHDRes and IERR, respectively, extending the gains to comparisons with lightweight models.

\begin{table}[t]
\centering\small
\setlength{\tabcolsep}{0pt}
\renewcommand{\arraystretch}{1.02}
\setlength{\arrayrulewidth}{0.3pt}
\caption{Quantitative comparison of dehazing performance on the UHD-Haze dataset~\cite{zheng2021bilateral}.}
\label{tab:uhd-haze}
\resizebox{0.90\linewidth}{!}{\begin{tabular*}{\linewidth}{@{}>{\centering\arraybackslash}p{\dimexpr.34\linewidth-\arrayrulewidth\relax}|>{\centering\arraybackslash}p{\dimexpr.20\linewidth-\arrayrulewidth\relax}|>{\centering\arraybackslash}p{.16\linewidth}>{\centering\arraybackslash}p{\dimexpr.14\linewidth-\arrayrulewidth\relax}|>{\centering\arraybackslash}p{.16\linewidth}@{}}
\toprule[0.8pt]
Methods & Venue & PSNR$\uparrow$ & SSIM$\uparrow$ & Param\\
\midrule[0.3pt]
UHD~\cite{zheng2021bilateral} & CVPR'21 & 18.04 & 0.811 & 34.5M\\
UHDformer~\cite{wang2024uhdformer} & AAAI'24 & 22.59 & 0.942 & \textbf{0.34M}\\
UHDDIP~\cite{wang2026uhddip} & TCSVT'26 & 22.14 & 0.941 & 0.81M\\
UHD-processer~\cite{liu2025uhdprocesser} & CVPR'25 & 23.24 & 0.953 & 1.60M\\
ERR~\cite{zhao2025err} & CVPR'25 & 25.12 & 0.950 & 1.13M\\
C$^2$SSM~\cite{wu2026c2ssm} & CVPR'26 & 24.08 & 0.942 & 2.71M\\
TSFormer~\cite{zheng2026tsformer} & TIP'26 & 24.88 & 0.953 & 3.38M\\
UHDPromer~\cite{wang2026uhdpromer} & IJCV'26 & 22.73 & 0.943 & 0.74M\\
IERR~\cite{zhao2026ierr} & TPAMI'26 & \underline{27.06} & 0.958 & 0.50M\\
UHDRes~\cite{zhao2026uhdres} & TCSVT'26 & 25.58 & \underline{0.961} & 0.40M\\
\midrule[0.3pt]
\method\ (ours) & -- & \textbf{27.37} & \textbf{0.964} & \textbf{0.34M}\\
\bottomrule[0.8pt]
\end{tabular*}
}
\end{table}

\begin{table*}[t]
\centering
\asfigure
\includegraphics[width=0.85\textwidth]{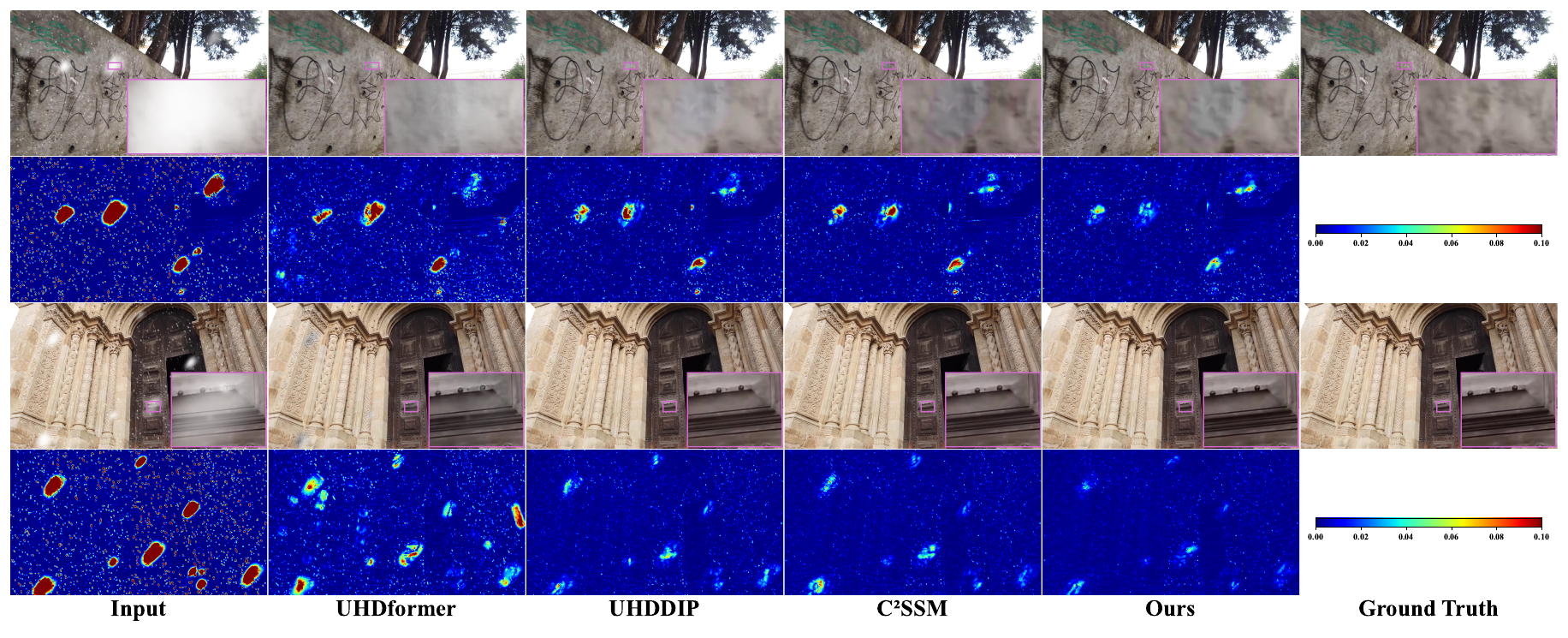}
\caption{Visual comparisons of desnowing performance on the UHD-Snow dataset~\cite{wang2026uhddip}. Error maps are shown beneath each row of images.}
\label{fig:uhd-snow-visual}
\vspace{2pt}
\astable
\centering\small
\setlength{\tabcolsep}{2pt}
\renewcommand{\arraystretch}{1.10}
\setlength{\arrayrulewidth}{0.3pt}
\caption{Comparison of LPIPS results on the UHD-Haze dataset~\cite{zheng2021bilateral}.}
\label{tab:uhd-haze-lpips}
\resizebox{0.90\textwidth}{!}{\begin{tabular*}{\textwidth}{@{\extracolsep{\fill}}c|*{8}{c}@{}}
\toprule[0.8pt]
Method & UHD~\cite{zheng2021bilateral} & UHDformer~\cite{wang2024uhdformer} & UHDDIP~\cite{wang2026uhddip} & UHD-processer~\cite{liu2025uhdprocesser} & ERR~\cite{zhao2025err} & UHDPromer~\cite{wang2026uhdpromer} & UHDRes~\cite{zhao2026uhdres} & Ours\\
\midrule[0.3pt]
LPIPS$\downarrow$ & 0.3593 & 0.1188 & 0.1049 & 0.1086 & 0.1190 & 0.1134 & \underline{0.1010} & \textbf{0.0922}\\
Venue & CVPR'21 & AAAI'24 & TCSVT'26 & CVPR'25 & CVPR'25 & IJCV'26 & TCSVT'26 & --\\
\bottomrule[0.8pt]
\end{tabular*}
}
\end{table*}

\subsubsection*{Image Dehazing Results}
On UHD-Haze (Table~\ref{tab:uhd-haze}), \method\ improves PSNR by 0.31\,dB over IERR with 32\% fewer parameters, improving reconstruction accuracy with a more compact model. Its LPIPS of 0.0922 is the lowest in Table~\ref{tab:uhd-haze-lpips}, indicating better perceptual similarity. Figure~\ref{fig:uhd-haze-visual} shows more uniform skies, faithful colors, and color histograms closer to those of the ground truth.

\begin{table}[t]
\centering\small
\setlength{\tabcolsep}{0pt}
\renewcommand{\arraystretch}{1.02}
\setlength{\arrayrulewidth}{0.3pt}
\caption{Comparison of quantitative results on the UHD-Snow dataset~\cite{wang2026uhddip}.}
\label{tab:uhd-snow}
\resizebox{0.90\linewidth}{!}{\begin{tabular*}{\linewidth}{@{}>{\centering\arraybackslash}p{\dimexpr.34\linewidth-\arrayrulewidth\relax}|>{\centering\arraybackslash}p{\dimexpr.20\linewidth-\arrayrulewidth\relax}|>{\centering\arraybackslash}p{.16\linewidth}>{\centering\arraybackslash}p{\dimexpr.14\linewidth-\arrayrulewidth\relax}|>{\centering\arraybackslash}p{.16\linewidth}@{}}
\toprule[0.8pt]
Methods & Venue & PSNR$\uparrow$ & SSIM$\uparrow$ & Param\\
\midrule[0.3pt]
Uformer~\cite{wang2022uformer} & CVPR'22 & 23.71 & 0.871 & 20.63M\\
Restormer~\cite{zamir2022restormer} & CVPR'22 & 24.14 & 0.869 & 26.12M\\
SFNet~\cite{cui2023sfnet} & ICLR'23 & 23.63 & 0.845 & 7.05M\\
UHDformer~\cite{wang2024uhdformer} & AAAI'24 & 36.61 & 0.988 & \textbf{0.34M}\\
UHDDIP~\cite{wang2026uhddip} & TCSVT'26 & 41.56 & 0.990 & 0.81M\\
C$^2$SSM~\cite{wu2026c2ssm} & CVPR'26 & \underline{42.45} & 0.990 & 2.71M\\
TSFormer~\cite{zheng2026tsformer} & TIP'26 & 41.82 & \underline{0.992} & 3.38M\\
\midrule[0.3pt]
\method\ (ours) & -- & \textbf{44.22} & \textbf{0.997} & \textbf{0.34M}\\
\bottomrule[0.8pt]
\end{tabular*}
}
\end{table}

\subsubsection*{Image Desnowing Results}
On UHD-Snow (Table~\ref{tab:uhd-snow}), \method\ improves PSNR by 1.77\,dB and SSIM by 0.007 over C$^2$SSM while using about 87\% fewer parameters. Figure~\ref{fig:uhd-snow-visual} shows recovered textures and architectural details, along with lower reconstruction errors, indicating better structural preservation.

\begin{table}[t]
\centering\small
\setlength{\tabcolsep}{0pt}
\renewcommand{\arraystretch}{1.02}
\setlength{\arrayrulewidth}{0.3pt}
\caption{Comparison of quantitative results on the UHD-LL dataset~\cite{li2023uhdfour}.}
\label{tab:uhd-ll}
\resizebox{0.90\linewidth}{!}{\begin{tabular*}{\linewidth}{@{}>{\centering\arraybackslash}p{\dimexpr.34\linewidth-\arrayrulewidth\relax}|>{\centering\arraybackslash}p{\dimexpr.20\linewidth-\arrayrulewidth\relax}|>{\centering\arraybackslash}p{.16\linewidth}>{\centering\arraybackslash}p{\dimexpr.14\linewidth-\arrayrulewidth\relax}|>{\centering\arraybackslash}p{.16\linewidth}@{}}
\toprule[0.8pt]
Methods & Venue & PSNR$\uparrow$ & SSIM$\uparrow$ & Param\\
\midrule[0.3pt]
Uformer~\cite{wang2022uformer} & CVPR'22 & 19.28 & 0.849 & 20.6M\\
Restormer~\cite{zamir2022restormer} & CVPR'22 & 22.25 & 0.871 & 26.1M\\
UHDFour~\cite{li2023uhdfour} & ICLR'23 & 26.22 & 0.900 & 17.5M\\
LLFormer~\cite{wang2023llformer} & AAAI'23 & 22.79 & 0.853 & 13.2M\\
UHDformer~\cite{wang2024uhdformer} & AAAI'24 & 27.11 & 0.927 & \textbf{0.34M}\\
Wave-Mamba~\cite{zou2024wavemamba} & MM'24 & 27.35 & 0.913 & 1.26M\\
UHD-processer~\cite{liu2025uhdprocesser} & CVPR'25 & 27.22 & 0.929 & 1.60M\\
ERR~\cite{zhao2025err} & CVPR'25 & 27.57 & \textbf{0.932} & 1.13M\\
UHDDIP~\cite{wang2026uhddip} & TCSVT'26 & 26.74 & 0.928 & 0.81M\\
C$^2$SSM~\cite{wu2026c2ssm} & CVPR'26 & 27.63 & \underline{0.931} & 2.71M\\
UHDPromer~\cite{wang2026uhdpromer} & IJCV'26 & 27.16 & 0.929 & 0.74M\\
IERR~\cite{zhao2026ierr} & TPAMI'26 & \underline{27.87} & \textbf{0.932} & 0.50M\\
UHDRes~\cite{zhao2026uhdres} & TCSVT'26 & 27.69 & \underline{0.931} & 0.40M\\
\midrule[0.3pt]
\method\ (ours) & -- & \textbf{27.94} & \textbf{0.932} & \textbf{0.34M}\\
\bottomrule[0.8pt]
\end{tabular*}
}
\end{table}

\begin{table*}[t]
\centering
\asfigure
\includegraphics[width=0.90\textwidth]{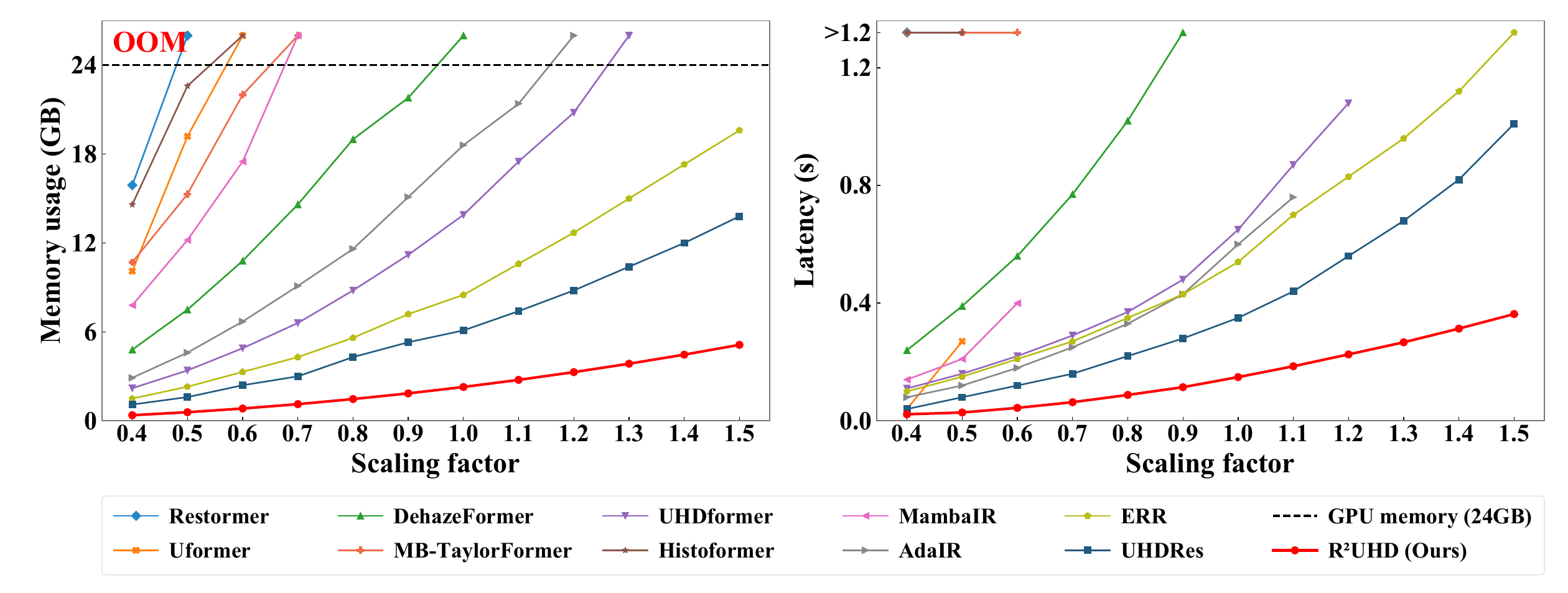}
\caption{Peak GPU memory (left) and inference latency (right) on a single RTX~4090
at scaled $2160\times3840$ resolutions. Baselines include
DehazeFormer~\cite{song2023dehazeformer},
MB-TaylorFormer~\cite{qiu2023mbtaylorformer},
Histoformer~\cite{sun2024histoformer}, and
MambaIR~\cite{guo2024mambair}. OOM denotes out of memory.}
\label{fig:biuhd_efficiency}
\vspace{2pt}
\astable
\centering\small
\setlength{\tabcolsep}{2pt}
\renewcommand{\arraystretch}{1.10}
\setlength{\arrayrulewidth}{0.3pt}
\caption{Parameters and FLOPs of UHD image restoration methods, measured at $1024\times1024$ resolution.}
\label{tab:model-complexity}
\resizebox{0.90\textwidth}{!}{\begin{tabular*}{\textwidth}{@{\extracolsep{\fill}}c|*{8}{c}@{}}
\toprule[0.8pt]
Method & UHD~\cite{zheng2021bilateral} & LLFormer~\cite{wang2023llformer} & UHDFour~\cite{li2023uhdfour} & UHDformer~\cite{wang2024uhdformer} & ERR~\cite{zhao2025err} & UDR-Mixer~\cite{chen2026udrmixer} & IERR~\cite{zhao2026ierr} & Ours\\
\midrule[0.3pt]
Param & 34.50M & 13.20M & 17.54M & \textbf{0.34M} & 1.13M & 4.90M & 0.50M & \textbf{0.34M}\\
FLOPs & 113.46G & 221.64G & 75.63G & 51.63G & 38.59G & 200.10G & 36.24G & \textbf{26.78G}\\
\bottomrule[0.8pt]
\end{tabular*}
}
\end{table*}

\subsubsection*{Low-light Image Enhancement Results}
On the UHD-LL benchmark (Table~\ref{tab:uhd-ll}), \method\ achieves the highest PSNR of 27.94\,dB and ties for the highest SSIM at 0.932. Compared with IERR, \method\ gains 0.07\,dB in PSNR while using about 32\% fewer parameters. At the same reported parameter count as UHDformer, \method\ improves PSNR by 0.83\,dB and SSIM by 0.005.

\begin{table}[t]
\centering\small
\caption{Ablation of closed-loop reciprocal refinement. G/F/RG denote detail-to-context guidance, context-to-detail feedback, and refined detail reused for guidance. PSNR/SSIM are reported.}
\label{tab:ablation-guidance}
\setlength{\tabcolsep}{0pt}
\renewcommand{\arraystretch}{1.10}
\begin{tabular*}{\linewidth}{@{}*{2}{>{\centering\arraybackslash}p{.055\linewidth}}>{\centering\arraybackslash}p{\dimexpr.055\linewidth-\arrayrulewidth\relax}|*{3}{>{\centering\arraybackslash}p{\dimexpr.23\linewidth-\arrayrulewidth\relax}|}>{\centering\arraybackslash}p{.145\linewidth}@{}}
\toprule
G & F & RG & 4K-Rain13K & UHD-Haze & UHD-Snow & Params\\
\midrule
$\times$ & $\times$ & -- & 34.54 / 0.953 & 26.47 / 0.962 & 42.46 / 0.996 & 0.290M\\
$\checkmark$ & $\times$ & -- & 34.92 / 0.954 & 26.99 / 0.963 & 43.45 / 0.996 & 0.321M\\
$\times$ & $\checkmark$ & -- & 34.75 / 0.953 &26.71 / 0.962 & 42.97 / 0.996 & 0.307M\\
\midrule
$\checkmark$ & $\checkmark$ & $\times$ &35.03 / 0.955 & 27.09 / 0.963 & 43.55 / 0.996 & 0.338M\\
$\checkmark$ & $\checkmark$ & $\checkmark$ & \textbf{35.24 / 0.956} & \textbf{27.37 / 0.964} & \textbf{44.22 / 0.997} & 0.338M\\
\bottomrule
\end{tabular*}
\end{table}

\begin{table}[t]
\centering\small
\setlength{\tabcolsep}{0pt}
\caption{Attention module ablations on the UHD-Snow dataset~\cite{wang2026uhddip}.
CA/SA/STA denote Channel Attention, standard Spatial Attention,
and Super Token Attention, respectively.}
\label{tab:ablation-attention}
\setlength{\arrayrulewidth}{0.3pt}
\begin{tabular*}{\linewidth}{@{}>{\raggedright\arraybackslash}p{\dimexpr.35\linewidth-\arrayrulewidth\relax}|*{2}{>{\centering\arraybackslash}p{.16\linewidth}}>{\centering\arraybackslash}p{.13\linewidth}>{\centering\arraybackslash}p{.20\linewidth}@{}}
\toprule
Attention Variant & PSNR$\uparrow$ & SSIM$\uparrow$ & Params & FLOPs\\
\midrule
CRA $\to$ CA & 42.842 & 0.9959 & 0.317M & 213.91G\\
CRA $\to$ SA & 42.804 & 0.9921 & 0.317M & 13112.56G\\
CRA $\to$ STA & 43.265 & 0.9959 & 0.317M & 211.39G\\
CRA $\to$ STA + RCM & 43.590 & 0.9962 & 0.342M & 219.72G\\
\midrule
CRA w/o RCM & 43.763 & 0.9962 & 0.305M & 202.77G\\
CRA w/o CRG & 43.926 & 0.9963 & 0.333M & 210.48G\\
\midrule
CRA (full) & \textbf{44.222} & \textbf{0.9966} & 0.338M & 211.89G\\
\bottomrule
\end{tabular*}
\end{table}

\begin{table}[t]
\centering\small
\setlength{\tabcolsep}{0pt}
\caption{Prototype count ablations on the UHD-Snow dataset~\cite{wang2026uhddip}.
$K$ denotes the number of learnable prototypes used by CRA
in the low-resolution context branch.}
\label{tab:ablation-prototypes}
\setlength{\arrayrulewidth}{0.3pt}
\begin{tabular*}{\linewidth}{@{}>{\centering\arraybackslash}p{\dimexpr.10\linewidth-\arrayrulewidth\relax}|*{5}{>{\centering\arraybackslash}p{.18\linewidth}}@{}}
\toprule
$K$ & PSNR$\uparrow$ & SSIM$\uparrow$ & LPIPS$\downarrow$ & Params & FLOPs\\
\midrule
4 & 43.833 & 0.9963 & 0.0068 & 0.336M & 209.46G\\
8 & 43.903 & 0.9964 & 0.0067 & 0.337M & 210.29G\\
16 & \textbf{44.222} & \textbf{0.9966} & \textbf{0.0065} & 0.338M & 211.89G\\
32 & 43.711 & 0.9963 & 0.0070 & 0.341M & 215.01G\\
\bottomrule
\end{tabular*}
\end{table}

\subsubsection*{Inference Efficiency}
\label{sec:efficiency}
\method's computational savings translate into lower measured inference costs. With 0.34M parameters, it requires 26.78G FLOPs on $1024\times1024$ patches, 48.1\% less than UHDformer at the same reported parameter count (Table~\ref{tab:model-complexity}). The FLOP count is also 26.1\% lower than IERR. Parameter count alone therefore does not capture the computational difference. In full-frame inference, \method\ maintains the lowest plotted memory usage and latency as both image dimensions increase (Figure~\ref{fig:biuhd_efficiency}). At a scaling factor of 1.5, it requires approximately 5\,GB and 0.36\,s, compared with 14\,GB and 1.0\,s for UHDRes, supporting its practical efficiency at larger resolutions.

\subsection{Ablation Studies and Discussions}
\label{sec:ablations}
We ablate guidance across three datasets, and attention and prototype count on UHD-Snow. Params and FLOPs cover the full model; bold marks the best quality scores.

\subsubsection*{Closed-Loop Reciprocal Refinement}
\label{sec:ablation-guidance}
Table~\ref{tab:ablation-guidance} examines whether reciprocal refinement benefits from both interaction directions and from reusing the refined detail state for subsequent guidance. Detail-to-context guidance and context-to-detail feedback each improve PSNR, with guidance providing larger gains across all three datasets. To isolate the value of closing the loop, we retain both directions but use the initial detail state $D_0$ to guide every stage. Feedback then supports detail reconstruction but cannot update the guidance supplied to subsequent context modeling. Replacing $D_0$ with the refined detail state improves PSNR by 0.21, 0.28, and 0.67\,dB on 4K-Rain13K, UHD-Haze, and UHD-Snow, respectively, without changing the architecture, parameters, or FLOPs. These consistent gains across datasets support closing the loop by refining the guidance source through contextual feedback.

\subsubsection*{Attention Modules}
\label{sec:ablation-cra}
\label{sec:ablation-attention}
Table~\ref{tab:ablation-attention} shows that CRA without RCM outperforms dense spatial attention at about $1/65$ of the full-model FLOPs. RCM adds 0.459\,dB with only 4.5\% additional FLOPs, while removing CRG reduces PSNR by 0.296\,dB. Although RCM also improves STA, full CRA remains more accurate, supporting the complementary benefits of center-level interaction and adaptive residual correction.

\subsubsection*{Number of Prototypes}
\label{sec:ablation-prototypes}
Table~\ref{tab:ablation-prototypes} evaluates the effect of prototype count on model performance. Increasing $K$ from 4 to 16 improves restoration quality, but a further increase to 32 raises computational cost and reduces quality. We therefore use $K=16$ to balance restoration quality with a compact spatial representation.

%% file: sec/5_conclusion.tex
\section{Conclusion}
\label{sec:discussion}
We presented \method, a lightweight network for UHD image restoration that closed the reciprocal refinement loop between global context and spatial detail. In each stage, detail features guided context modeling, and the updated context refined the detail state used to guide the next context update. CRA kept repeated context updates efficient by restricting self-attention to cluster centers. It preserved the complete clustering residual and refined it with gated low- and high-frequency corrections from local depthwise convolutions. Across four UHD restoration tasks, \method\ achieved state-of-the-art restoration quality with 0.34M parameters while reducing inference latency and peak GPU memory usage. Ablation studies supported reciprocal refinement and adaptive residual correction. Future work will focus on reducing memory consumption at higher resolutions and improving generalization to real-world degradations.

%% file: suppl.tex
\appendix
\raggedbottom

\begingroup
\setlength{\intextsep}{10pt}

\section{Stage-wise Context--Detail Visualization}
\label{sec:suppl-stages}

\begin{figure}[H]
  \centering
  \includegraphics[width=\linewidth]{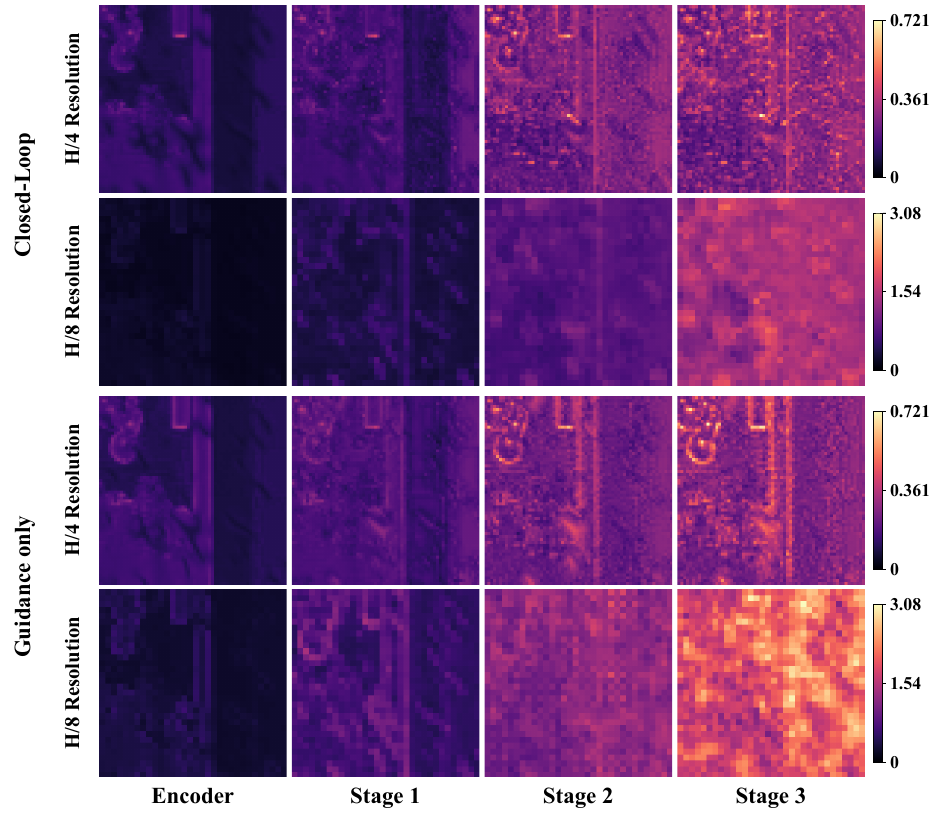}
  \caption{\textbf{Context and detail activations across refinement stages.} Closed-loop refinement (top) and guidance only (bottom), with detail and context branches at $H/4$ and $H/8$ resolutions, respectively. Columns show encoder features and stages 1--3.}
  \label{fig:suppl-stages}
\end{figure}

\section{Residual Correction Visualization}
\label{sec:suppl-rcm}

\begin{figure}[H]
  \centering
  \includegraphics[width=\linewidth]{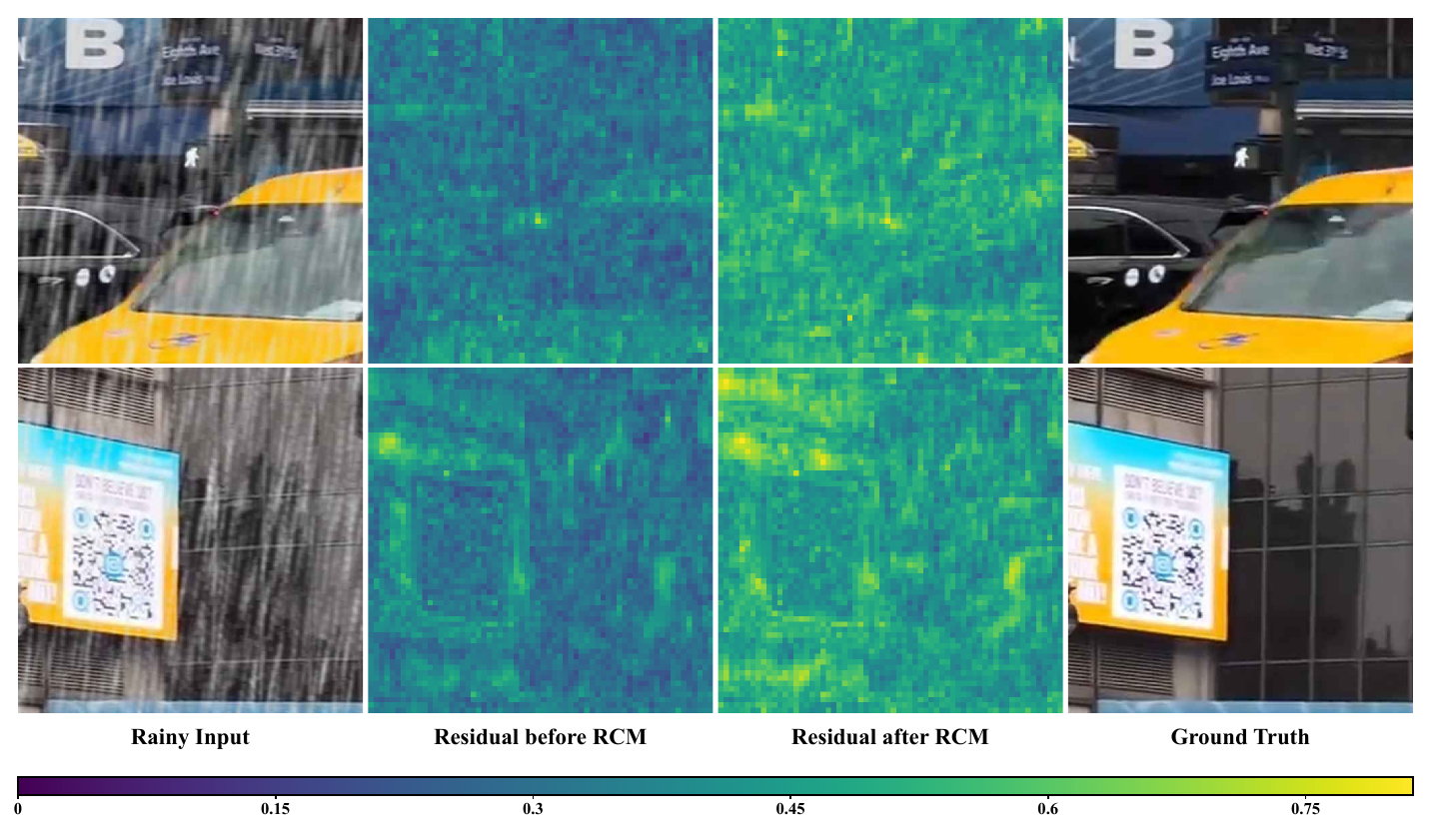}
  \caption{\textbf{Residual Correction Module (RCM) visualization.} From left to right: rainy input, residual responses before RCM, residual responses after RCM, and ground truth.}
  \label{fig:suppl-rcm}
\end{figure}

\section{Implementation Details}
\label{sec:suppl-implementation}

We implement \method\ in BasicSR using Python~3.8, \mbox{PyTorch~2.4.1}, and CUDA~12.1. The training objective combines pixel-wise $\ell_1$, SSIM-based, and FFT-domain $\ell_1$ losses with respective weights of 1.0, 0.25, and 0.1.

\endgroup
\newpage
\begingroup
\setlength{\intextsep}{0pt}
\captionsetup[table]{skip=4pt}
\makeatletter
\def\cvprsection{\@startsection{section}{1}{\z@}
  {-6pt plus -1pt minus -1pt}{5pt}{\large\bf}}
\makeatother
\section{Ablation on the Number of Stages}
\label{sec:suppl-stage-count}

\begin{table}[H]
  \centering
  \small
  \caption{\textbf{Stage-count ablation on UHD-Snow.}}
  \label{tab:suppl-stage-count}
  \setlength{\tabcolsep}{0pt}
  \setlength{\arrayrulewidth}{0.3pt}
  \renewcommand{\arraystretch}{1.15}
  \begin{tabular}{@{}>{\centering\arraybackslash}p{\dimexpr.07\linewidth-\arrayrulewidth\relax}|>{\centering\arraybackslash}p{.17\linewidth}>{\centering\arraybackslash}p{.14\linewidth}>{\centering\arraybackslash}p{.17\linewidth}>{\centering\arraybackslash}p{.19\linewidth}>{\centering\arraybackslash}p{.26\linewidth}@{}}
    \toprule
    \multirow{2}{*}{$T$} & PSNR$\uparrow$ & \multirow{2}{*}{SSIM$\uparrow$}
        & Params$\downarrow$ & Latency$\downarrow$ & GPU Memory$\downarrow$ \\
        & (dB) & & (M) & (ms) & (GiB) \\
    \midrule
    1 & 41.66 & 0.991 & 0.142 & 97.87  & 2.126 \\
    2 & 42.76 & 0.995 & 0.240 & 123.15 & 2.126 \\
    3 & 44.22 & 0.997 & 0.338 & 148.52 & 2.127 \\
    4 & 44.34 & 0.997 & 0.436 & 173.79 & 2.127 \\
    5 & 44.41 & 0.997 & 0.535 & 199.18 & 2.128 \\
    \bottomrule
  \end{tabular}
\end{table}

\section{Additional Benchmark Results}
\label{sec:suppl-uhd-rain}

\begin{table}[H]
  \centering
  \small
  \caption{\textbf{Quantitative comparison on UHD-Rain.}}
  \label{tab:suppl-uhd-rain}
  \setlength{\tabcolsep}{0pt}
  \setlength{\arrayrulewidth}{0.3pt}
  \renewcommand{\arraystretch}{1.10}
  \begin{tabular}{@{}>{\centering\arraybackslash}p{\dimexpr.30\linewidth-\arrayrulewidth\relax}|>{\centering\arraybackslash}p{\dimexpr.22\linewidth-\arrayrulewidth\relax}|>{\centering\arraybackslash}p{.16\linewidth}>{\centering\arraybackslash}p{\dimexpr.15\linewidth-\arrayrulewidth\relax}|>{\centering\arraybackslash}p{.17\linewidth}@{}}
    \toprule
    Method & Venue & PSNR$\uparrow$ & SSIM$\uparrow$ & Params$\downarrow$ \\
    \midrule
    Uformer & CVPR'22 & 19.49 & 0.716 & 20.6M \\
    Restormer & CVPR'22 & 19.41 & 0.711 & 26.1M \\
    SFNet & ICLR'23 & 20.10 & 0.709 & 7.05M \\
    UHDformer & AAAI'24 & 37.34 & 0.974 & \textbf{0.34M} \\
    UHDDIP & TCSVT'26 & 40.17 & 0.982 & 0.81M \\
    TSFormer & TIP'26 & \underline{40.40} & \underline{0.983} & 3.38M \\
    \midrule
    \method\ (ours) & -- & \textbf{41.81} & \textbf{0.988} & \textbf{0.34M} \\
    \bottomrule
  \end{tabular}
\end{table}

\begin{table}[H]
  \centering
  \small
  \caption{\textbf{Quantitative comparison on UHD-LOL4K.}}
  \label{tab:suppl-uhd-lol4k}
  \setlength{\tabcolsep}{0pt}
  \setlength{\arrayrulewidth}{0.3pt}
  \renewcommand{\arraystretch}{1.10}
  \begin{tabular}{@{}>{\centering\arraybackslash}p{\dimexpr.30\linewidth-\arrayrulewidth\relax}|>{\centering\arraybackslash}p{\dimexpr.22\linewidth-\arrayrulewidth\relax}|>{\centering\arraybackslash}p{.16\linewidth}>{\centering\arraybackslash}p{\dimexpr.15\linewidth-\arrayrulewidth\relax}|>{\centering\arraybackslash}p{.17\linewidth}@{}}
    \toprule
    Method & Venue & PSNR$\uparrow$ & SSIM$\uparrow$ & Params$\downarrow$ \\
    \midrule
    NSEN & MM'23 & 29.49 & 0.980 & 2.67M \\
    UHDFour & ICLR'23 & 36.12 & 0.990 & 17.5M \\
    LLFormer & AAAI'23 & 37.33 & 0.988 & 13.2M \\
    UHDformer & AAAI'24 & 36.28 & 0.989 & \textbf{0.34M} \\
    Wave-Mamba & MM'24 & 37.43 & 0.990 & 1.25M \\
    D2Net & WACV'25 & 37.73 & \underline{0.992} & 5.22M \\
    C$^2$SSM & CVPR'26 & \underline{39.61} & \underline{0.992} & 2.71M \\
    \midrule
    \method\ (ours) & -- & \textbf{43.59} & \textbf{0.997} & \textbf{0.34M} \\
    \bottomrule
  \end{tabular}
\end{table}

\section{Additional LPIPS Comparisons}
\label{sec:suppl-lpips}

\begin{table}[H]
  \centering
  \small
  \caption{\textbf{LPIPS$\downarrow$ comparison on other datasets.}}
  \label{tab:suppl-lpips}
  \setlength{\tabcolsep}{2pt}
  \setlength{\arrayrulewidth}{0.3pt}
  \renewcommand{\arraystretch}{1.10}
  \begin{tabular*}{\linewidth}{@{\extracolsep{\fill}}l|cccc@{}}
    \toprule
    Method & {\footnotesize UHD-Snow} & {\footnotesize 4K-Rain13K} & {\footnotesize UHD-Rain} & {\footnotesize UHD-LOL4K} \\
    \midrule
    Uformer & 0.310 & -- & 0.460 & 0.034 \\
    Restormer & 0.319 & 0.173 & 0.478 & 0.023 \\
    SFNet & 0.353 & -- & 0.477 & -- \\
    UHDformer & 0.025 & -- & 0.055 & \underline{0.020} \\
    UHDDIP & \underline{0.018} & -- & \underline{0.030} & -- \\
    DRSformer & -- & 0.171 & -- & -- \\
    UDR-Mixer & -- & 0.133 & -- & -- \\
    ERR & -- & \underline{0.120} & -- & -- \\
    \midrule
    \method\ (ours) & \textbf{0.0065} & \textbf{0.115} & \textbf{0.024} & \textbf{0.011} \\
    \bottomrule
  \end{tabular*}
\end{table}

\endgroup

\onecolumn
\section{Additional Visual Comparisons}
\label{sec:suppl-comparisons}

\begingroup
\centering
\captionsetup{hypcap=false,skip=4pt}
\includegraphics[width=0.9\textwidth]{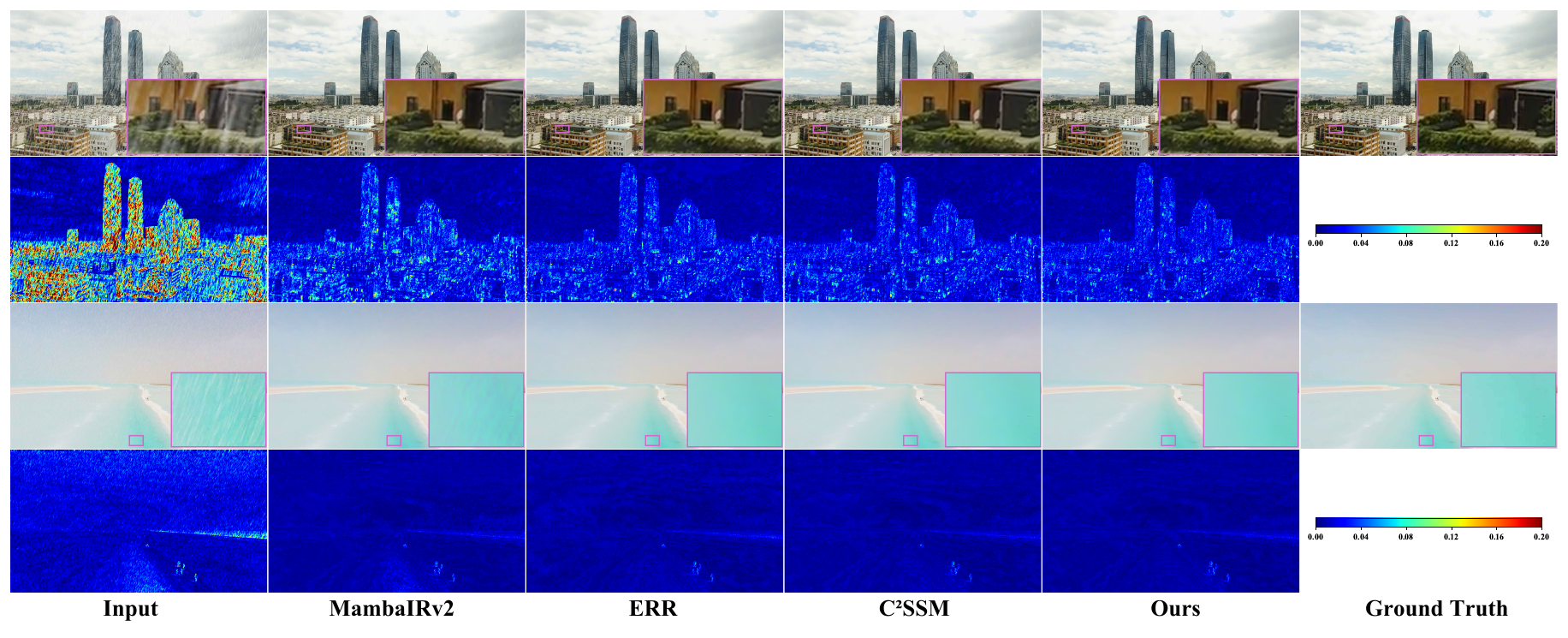}
\captionof{figure}{Visual comparisons of deraining performance on the 4K-Rain13K dataset. Error maps are shown beneath each image row.}
\label{fig:suppl-rain}

\vspace{3pt}
\includegraphics[width=0.9\textwidth]{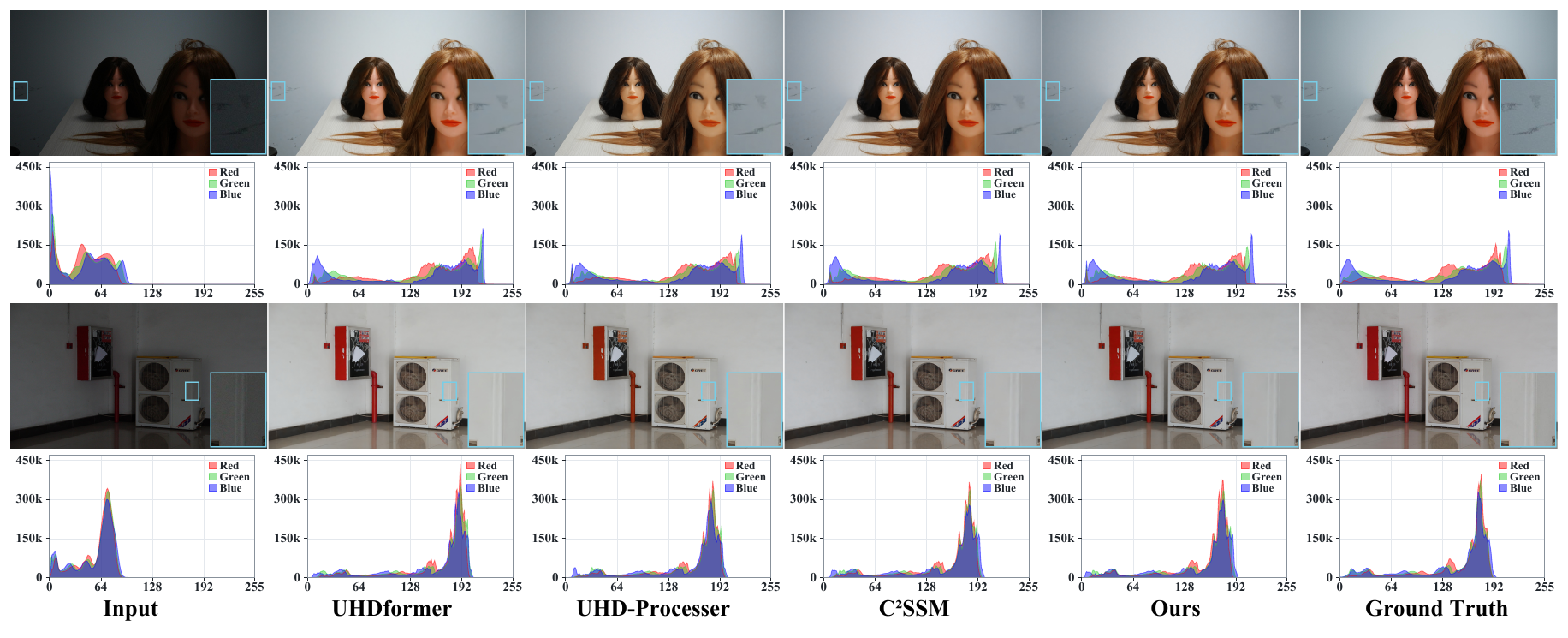}
\captionof{figure}{Visual comparisons of low-light enhancement on the UHD-LL dataset. RGB histograms appear beneath each image row.}
\phantomsection\label{fig:suppl-lowlight}

\vspace{3pt}
\includegraphics[width=0.9\textwidth]{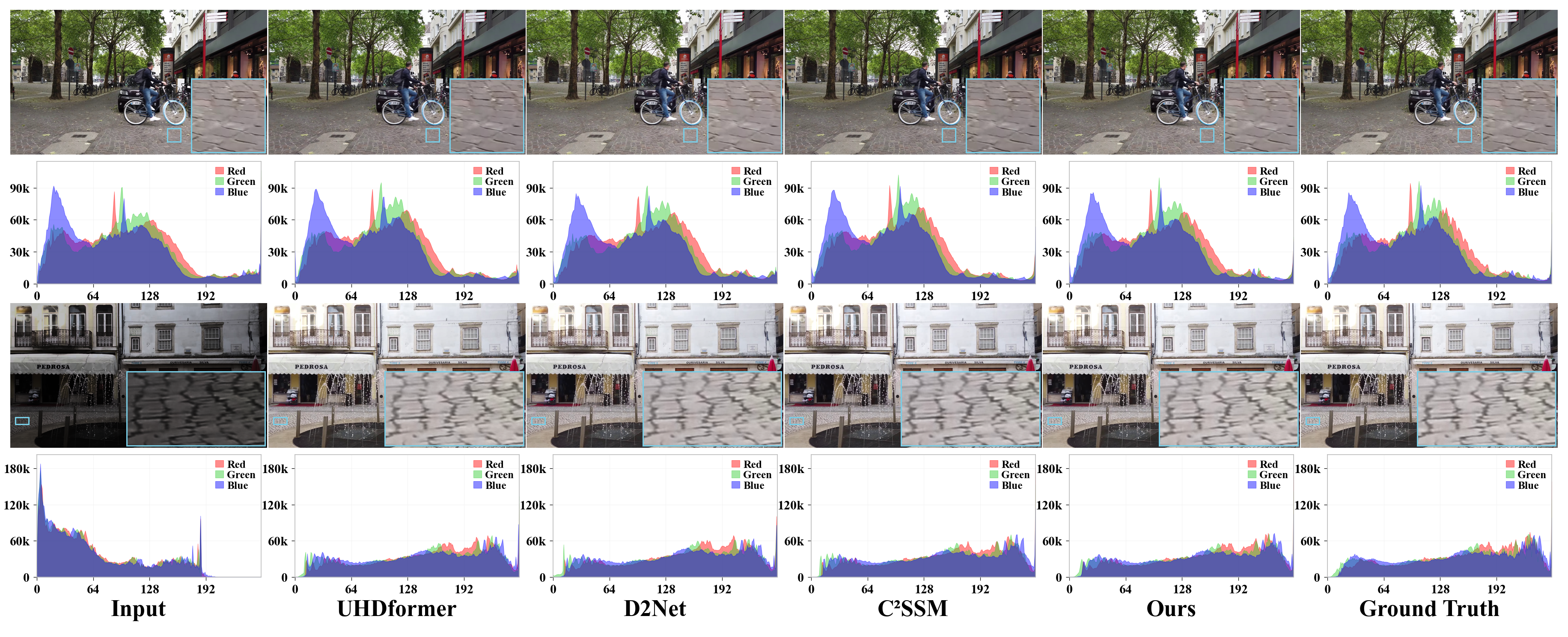}
\captionof{figure}{Visual comparisons of low-light enhancement on the UHD-LOL4K dataset. RGB histograms appear beneath each image row.}
\phantomsection\label{fig:suppl-lol4k}
\par
\endgroup

\twocolumn
\section{Additional Discussions}
\label{sec:suppl-discussions}

\noindent\textbf{Stage-wise reciprocal refinement.} Figure~\ref{fig:suppl-stages} compares closed-loop refinement with guidance alone across stages. The more structured context responses with closed-loop refinement are consistent with contextual feedback refining the detail features that guide subsequent context updates.

\smallskip
\noindent\textbf{Residual correction.} Figure~\ref{fig:suppl-rcm} shows stronger responses along local structures after residual correction. RCM adds gated low- and high-frequency corrections to the full clustering residual, allowing local refinement to complement center-based context modeling.

\smallskip
\noindent\textbf{Number of stages.} Table~\ref{tab:suppl-stage-count} reports the stage-count ablation on UHD-Snow, with all inference measurements taken on the same NVIDIA RTX~4090 GPU. Each additional stage adds about 25\,ms of latency and 0.098M parameters. The second and third stages improve PSNR by 1.10 and 1.46\,dB, respectively, whereas the fourth and fifth add only 0.12 and 0.07\,dB. SSIM remains at 0.997 at the reported precision. These two stages increase latency by 34\% and parameters by 58\% for just 0.19\,dB. We therefore use three stages, achieving 44.22\,dB at 148.52\,ms per image.

\smallskip
\noindent\textbf{Additional benchmark results.} Tables~\ref{tab:suppl-uhd-rain} and~\ref{tab:suppl-uhd-lol4k} report results on UHD-Rain and UHD-LOL4K, respectively. On both benchmarks, \method\ achieves the highest listed PSNR and SSIM with 0.34M parameters, jointly the smallest parameter count among the compared methods.

\smallskip
\noindent\textbf{LPIPS comparisons.} \method\ achieves the lowest listed LPIPS on all four datasets in Table~\ref{tab:suppl-lpips}. These results suggest that \method\ better preserves perceptual similarity to the ground truth across the evaluated restoration tasks.

\smallskip
\noindent\textbf{Visual comparisons.} Figure~\ref{fig:suppl-rain} illustrates rain removal with preserved local structures. Figures~\ref{fig:suppl-lowlight} and~\ref{fig:suppl-lol4k} show low-light enhancement on UHD-LL and UHD-LOL4K, respectively, with brightness and colors closer to the ground truth.